\documentclass{article}

 \usepackage[dblblindworkshop, final]{neurips_2026}

\workshoptitle{PhysWorldAI}

\usepackage[utf8]{inputenc} 
\usepackage[T1]{fontenc}    
\usepackage{hyperref}       
\usepackage{url}            
\usepackage{booktabs}       
\usepackage{amsfonts}       
\usepackage{nicefrac}       
\usepackage{microtype}      
\usepackage{xcolor}         
\usepackage{booktabs} 
\usepackage{graphicx}
\usepackage{caption}

\usepackage{booktabs}
\usepackage{multirow}
\usepackage[dvipsnames]{xcolor}
\usepackage{soul}

\usepackage{algorithm}
\usepackage{algpseudocode}
\usepackage{amsmath}
\usepackage{natbib}

\title{City-Mesh3R-v2: Efficient and High-Quality City-Scale 3D Mesh Reconstruction}

\author{%
  Sourav Ghosh\textsuperscript{*}
  \quad
  Sayan Paul\textsuperscript{*}
  \quad
  Soumyadip Maity
  \quad
  Siddharth Katageri
  \quad
  Sanjana Sinha
  \\
  Visual Computing and Embodied AI, TCS Research, India \\
  \begingroup
  \sbox{0}{\texttt{\{g.sourav10,p.sayan,soumyadip.maity,siddharth.katageri,sanjana.sinha\}@tcs.com}}%
  \rlap{\makebox[\wd0][c]{\raisebox{-12pt}[0pt][0pt]{\normalfont\small Project Page : \url{https://citymesh3r.github.io/v2/}}}}%
  \usebox{0}%
  \endgroup
}

\begin{document}

\maketitle

\begingroup
\renewcommand{\thefootnote}{\fnsymbol{footnote}}
\footnotetext[1]{These authors contributed equally. The order among them was determined randomly.}
\endgroup

\begin{abstract}
High-fidelity, simulation-ready city-scale 3D mesh reconstruction from multi-view RGB images remains an open challenge due to the scale and geometric complexity of recovering fine-grained urban surfaces solely from 2D image cues. Existing scalable approaches typically adopt hierarchical pipelines based on scene partitioning, per-partition Gaussian or mesh reconstruction, and subsequent global geometry merging. However, these methods often produce irregular mesh surfaces and structural distortions that limit their suitability for downstream simulation applications. In this paper, we propose a novel mesh optimization framework based on a three-stage hybrid optimization strategy that jointly improves convergence, geometric fidelity, and surface regularity while preserving fine-grained urban details. We further introduce a detail-aware surface regularization loss that suppresses local mesh artifacts, including noise and geometric distortions. City-Mesh3R-v2 also enhances the scalability of city-scale reconstruction through boundary-aware partition optimization, which stabilizes mesh refinement. Experiments on large-scale urban reconstruction benchmarks demonstrate that City-Mesh3R-v2 achieves higher geometric accuracy and superior mesh quality than the compared state-of-the-art city-scale reconstruction methods. The proposed frozen boundary support band enables up to a 3$\times$ speedup in mesh refinement relative to City-Mesh3R, while the complete pipeline achieves the lowest average end-to-end runtime to reconstruct the mesh surface from the sparse SFM, among the evaluated methods. These results highlight the effectiveness of City-Mesh3R-v2 for scalable, efficient, and simulation-ready city-scale 3D mesh reconstruction.
\end{abstract}

\begin{figure*}[t]
    \centering
    \includegraphics[width=\textwidth]{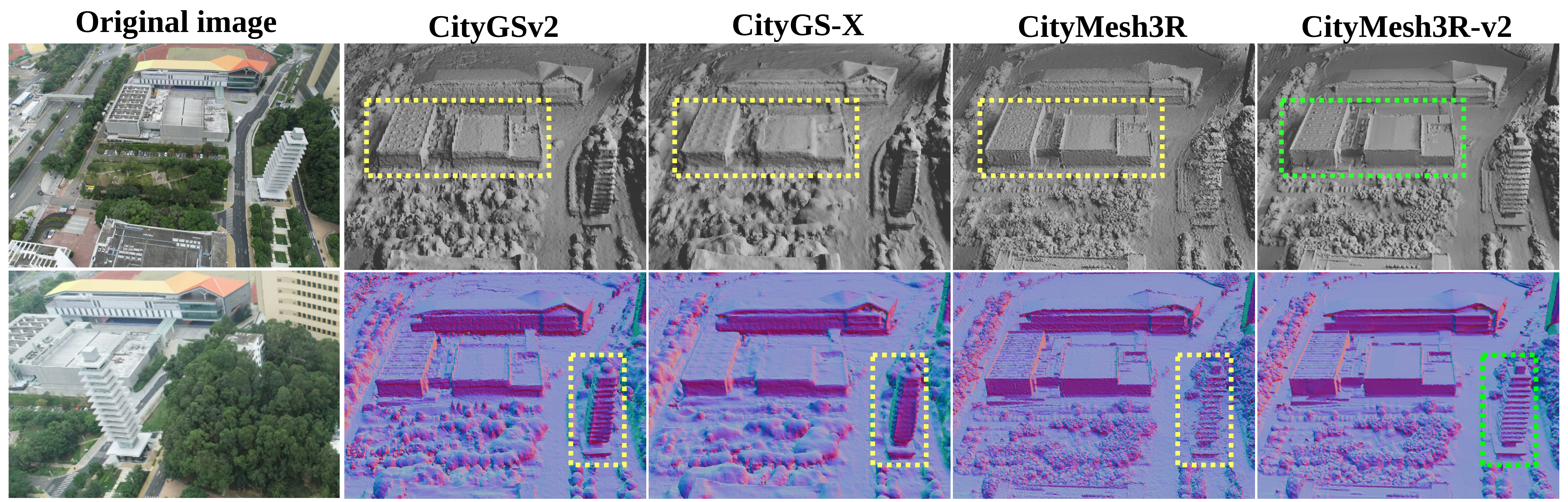}
    
    \captionof{figure}{
    Our method reconstructs simulation-ready watertight 3D meshes
    with high geometric fidelity and smooth surface normals from
    input multi-view images of large-scale urban scenes from the
    GauU-Scene dataset~\cite{xiong2024gauuscenescenereconstructionbenchmark}.
    In contrast, existing methods~\cite{gao2025citygs,liu2024citygaussianv2, paul2026citymesh3r}
    produce meshes with irregular surface normals, missing regions,
    and inaccurate geometric details.
    }
    \label{fig:teaser}
\end{figure*}

\section{Introduction}

City-scale 3D reconstruction from unconstrained multi-view imagery is a key
enabler for urban digital twins, infrastructure monitoring, disaster
management, robotics, and large-scale simulation. Yet reconstructing
high-fidelity, simulation-ready meshes at city scale remains difficult:
urban scenes are geometrically complex, large in extent, and contain many
thin, high-frequency, and topologically challenging structures.

Recent large-scale NeRF- and Gaussian-based methods achieve impressive
novel-view synthesis, but their representations are not inherently optimized
for accurate, watertight mesh reconstruction. Surface extraction often requires
additional processing and may still produce holes, self-intersections,
topological artifacts, or missing thin structures, limiting direct use in
physics-based applications such as flood simulation. City-Mesh3R~\cite{paul2026citymesh3r} addresses this problem with a scalable
partitioned pipeline for city-scale mesh reconstruction. However, its final
surface quality and efficiency are strongly determined by the per-partition
mesh-refinement stage. The first-order optimization strategy inherited from
Continuous Remeshing~\cite{continuousremeshing} can converge slowly and leave
residual geometric artifacts, while retaining redundant geometry outside each
partition further increases refinement cost.

We present \textbf{City-Mesh3R-v2}, an improved mesh-refinement framework for
scalable city-scale reconstruction that targets geometric fidelity,
optimization stability, and computational efficiency while retaining adaptive mesh refinement.

Our contributions are summarized as follows:

\begin{itemize}
    \item We develop a three-stage hybrid optimization framework combining L-BFGS optimization and curvature-aware continuous remeshing for efficient geometry-topology refinement.

    \item We propose a detail-aware normal consistency regularization that improves surface smoothness and geometric fidelity without oversmoothing fine-scale urban structures.

    \item We introduce a frozen boundary support band for stable optimization of partitioned city-scale meshes while substantially reducing mesh-refinement runtime.

    \item We further introduce a controlled whole-scene evaluation protocol that reduces dependence on mesh tessellation density and enables consistent comparison across methods.
\end{itemize}

Extensive experiments show that City-Mesh3R-v2 achieves the best F1-score on three of four evaluated scenes and the highest recall on all scenes among the compared city-scale reconstruction methods. It also attains the lowest average end-to-end runtime (sparse SFM to mesh surface), demonstrating strong geometric fidelity together with improved computational efficiency.

\label{sec:intro}

\section{Related Work}

\textbf{Surface Reconstruction from Multiview Images :}
Surface-aware Gaussian methods such as SuGaR~\cite{guedon2024sugar},
GOF~\cite{yu2024gaussian}, 2DGS~\cite{huang20242d},
PGSR~\cite{chen2024pgsr}, GeoSVR~\cite{li2025geosvr},
3DGSR~\cite{lyu20243dgsr}, and SurfaceSplat~\cite{gao2025surfacesplat}
improve geometry by constraining Gaussians toward surfaces, while
MILo~\cite{guedon2025milo}, MeshSplatting~\cite{Held2025MeshSplatting}, and
Radiance Meshes~\cite{mai2025radiancemeshesvolumetricreconstruction}
incorporate mesh-aware optimization more directly. However, obtaining
simulation-ready meshes from NeRF/Gaussian representations often still
requires TSDF fusion, Poisson reconstruction, or mesh post-processing; these
pipelines are computationally demanding and generally not designed for
city-scale watertight reconstruction.

\noindent
\textbf{City-Scale 3D Reconstruction :}
Block-NeRF~\cite{tancik2022block}, Mega-NeRF~\cite{turki2022mega}, and
SuperNeRF~\cite{zhang2024supernerf} scale neural reconstruction through spatial
partitioning, while Gaussian methods including
VastGaussian~\cite{lin2024vastgaussian}, DOGS~\cite{chen2024dogs},
CityGaussian~\cite{liu2024citygaussian},
CityGaussianV2~\cite{liu2024citygaussianv2},
CityGS-X~\cite{gao2025citygs}, GigaGS~\cite{chen2025gigags},
ULSR-GS~\cite{li2024ulsr}, and Horizon-GS~\cite{jiang2025horizon}
improve scalability, rendering quality, and geometry through distributed or
hierarchical representations. These methods primarily target large-scale
radiance-field or Gaussian rendering, and accurate explicit meshes typically
require a separate extraction stage such as TSDF fusion.

City-Mesh3R~\cite{paul2026citymesh3r} instead targets dense watertight
city-scale meshes using a sparse-to-dense hierarchical pipeline: images are
clustered, distributed SfM builds the sparse model, the scene is spatially
partitioned, partitions are independently reconstructed and refined, and the
results are stitched. Its refinement uses curvature-aware continuous
remeshing (a modified variant of ~\cite{continuousremeshing}), interleaving first-order vertex
optimization with topology updates. Although this enables adaptive
tessellation, first-order optimization can limit convergence and geometric
precision. Moreover, retaining all geometry observed by each partition's
selected cameras, including geometry outside the partition boundary, preserves
rendering support but increases optimized vertices/faces, runtime, and memory. These limitations highlight the need for a mesh refinement framework that jointly improves geometric fidelity, topology adaptation, and computational efficiency for city-scale surface reconstruction.

\begin{figure*}[t]
    \centering
    \includegraphics[width=\textwidth]{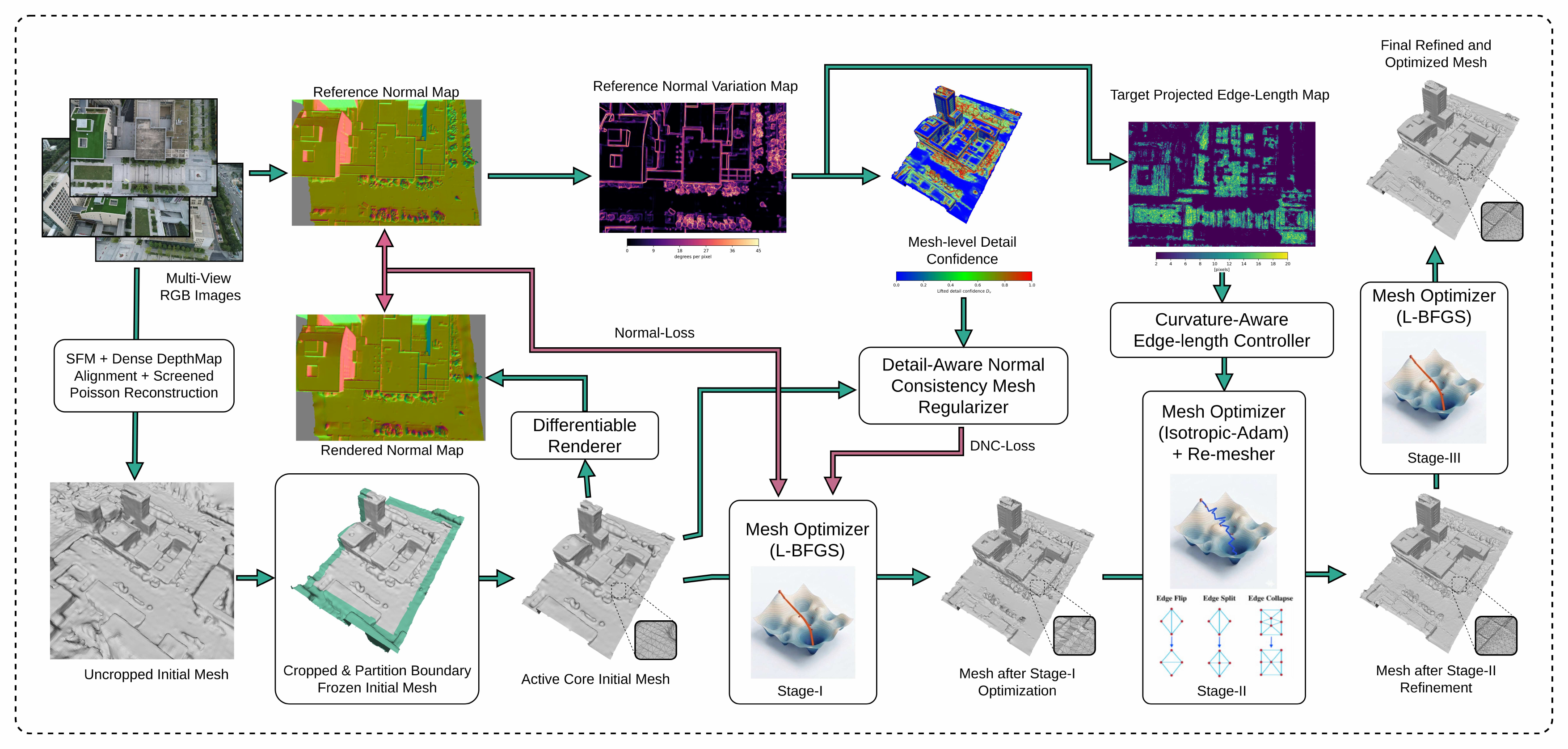}
    
    \captionof{figure}{Architecture diagram of per-partition mesh refinement in City-Mesh3R-v2: Images associated with each partition of the sparse SfM model are used for dense reconstruction and screened Poisson initialization, followed by the proposed frozen-boundary stabilization. This mesh is then processed by the three-stage optimization/refinement pipeline, where both mesh optimization and adaptive remeshing are guided by reference cues derived from monocular normal maps.
    }
    
    \label{fig:arch}
\end{figure*}

\section{Methodology}
\subsection{Preliminaries and Method Overview}

\label{sec:method_preliminaries_overview}
Given a set of sparse multi-view images of a city, our goal is to reconstruct a high-fidelity, simulation-ready 3D mesh that accurately captures complex urban structures. Following City-Mesh3R~\cite{paul2026citymesh3r}, we adopt a coarse-to-fine hierarchical pipeline. A sparse point cloud reconstructed via the distributed SFM approach in \cite{paul2026citymesh3r}. The city-scale sparse point cloud geometry is used for dense surface reconstruction via area-partitioning, per-partition mesh surface recovery and stitching of meshes accross partitions. While this coarse-to-fine divide-and-conquer framework in \cite{paul2026citymesh3r} enables scalable city-scale reconstruction, the quality of mesh surface reconstructed in \cite{paul2026citymesh3r} remains susceptible to noise, geometric artifacts due to inefficient mesh optimization. 

To address these limitations of CityMeshR \cite{paul2026citymesh3r}, we introduce \textbf{\textit{three key technical improvements}} as shown in Fig. \ref{fig:arch} : (i) a detail-aware normal consistency regularization that suppresses surface artifacts while preserving fine structures, (ii) a hybrid optimization strategy combining L-BFGS with curvature-aware continuous remeshing for improved convergence and geometric fidelity and (iii) boundary-aware partition stabilization.

\subsection{Detail-Aware Normal Consistency}
\label{sec:detail_aware_nc}

Given an initial partition mesh $\mathcal{M}=(\mathcal{V},\mathcal{F})$, with
vertex set $\mathcal{V}$ and face set $\mathcal{F}$, initialized by screened
Poisson reconstruction following~\cite{paul2026citymesh3r}, we optimize its
vertex positions using differentiable normal rendering. For each selected view
$i\in\mathcal{I}$, the rendered normal map
$\hat{\mathbf{N}}_i(\mathcal{M})$ is compared with a monocular reference normal
map $\mathbf{N}_i$ predicted by
~\cite{wang2025mogeunlockingaccuratemonocular}:
\begin{equation}
\mathcal{L}_{\mathrm{normal}}
=
\frac{1}{|\mathcal{I}|}
\sum_{i\in\mathcal{I}}
\frac{1}{|\Omega_i|}
\sum_{\mathbf{p}\in\Omega_i}
\left(
1-
\left\langle
\hat{\mathbf{N}}_i(\mathbf{p}),
\mathbf{N}_i(\mathbf{p})
\right\rangle
\right),
\label{eq:normal_loss}
\end{equation}
where $\mathcal{I}$ is the set of optimization views, $\Omega_i$ is the set of
valid rendered/reference pixels in view $i$, $\mathbf{p}$ denotes a pixel, and
$\langle\cdot,\cdot\rangle$ denotes cosine similarity. Although dense and rich
in high-frequency geometric cues, monocular normals may contain local noise and
view-dependent inconsistencies~\cite{Xiao_2026_CVPR,10655715}; optimizing only
Eq.~\eqref{eq:normal_loss} can therefore introduce surface oscillations, bumps,
and fold-like artifacts, particularly in planar regions
(Fig.~\ref{fig:nc_ablation_figure}).

Normal consistency (NC) suppresses such artifacts by regularizing adjacent face
normals, but uniform NC cannot distinguish noise from genuine normal
discontinuities and may oversmooth roof boundaries, facade details, and thin or
high-curvature structures. We therefore modulate the regularization using local
variation in the reference normal maps. For each view, a 2D detail confidence
is computed and lifted to the mesh (Fig~\ref{fig:arch}) :
\begin{equation}
\begin{aligned}
d_i(\mathbf{p})
&=\phi\!\left(\|\nabla\mathbf{N}_i(\mathbf{p})\|\right)\in[0,1],
&\qquad
D_v
&=\operatorname{agg}_{i\in\mathcal{I}(v)}
d_i\!\left(\pi_i(\mathbf{x}_v)\right)\in[0,1],
\\[-1pt]
D_e&=\max(D_u,D_v),
&
w_e&=\alpha_{\min}+(1-\alpha_{\min})(1-D_e)
\in[\alpha_{\min},1].
\end{aligned}
\label{eq:detail_weighting}
\end{equation}
Here, $\nabla\mathbf{N}_i$ measures local reference-normal variation,
$\phi(\cdot)$ monotonically maps it to $[0,1]$, and larger $d_i$ indicates
stronger local detail. For vertex $v$ at position $\mathbf{x}_v$,
$\pi_i(\mathbf{x}_v)$ denotes its projection into view $i$,
$\mathcal{I}(v)$ its valid visible-view set, and
$\operatorname{agg}(\cdot)$ a robust multi-view aggregation, yielding vertex
confidence $D_v$. For edge $e=(u,v)$, we use
$D_e=\max(D_u,D_v)$ so that high detail at either endpoint protects the edge.
The resulting weight $w_e$ gives near-full smoothing in low-detail regions and
reduced smoothing near high-detail structures, while the floor
$\alpha_{\min}>0$ retains a nonzero consistency penalty everywhere. These
confidences only modulate regularization and are not reconstruction targets.

Let $\mathcal{A}$ denote the set of adjacent face pairs $(f,g,e)$, where faces
$f$ and $g$ share edge $e$ and have unit normals $\mathbf{n}_f$ and
$\mathbf{n}_g$. Uniform NC and the proposed DNC are
\begin{equation}
\begin{aligned}
\mathcal{L}_{\mathrm{NC}}
&=
\frac{1}{|\mathcal{A}|}
\sum_{(f,g,e)\in\mathcal{A}}
\!\left(1-\langle\mathbf{n}_f,\mathbf{n}_g\rangle\right),
&\qquad
\mathcal{L}_{\mathrm{DNC}}
&=
\frac{
\sum_{(f,g,e)\in\mathcal{A}}
w_e\!\left(1-\langle\mathbf{n}_f,\mathbf{n}_g\rangle\right)
}{
\sum_{(f,g,e)\in\mathcal{A}}w_e+\epsilon
},
\end{aligned}
\label{eq:nc_dnc}
\end{equation}
where $\epsilon>0$ ensures numerical stability. Thus, uniform NC weights every
mesh edge equally, whereas DNC preserves strong smoothing in planar regions
while reducing it around high-detail structures.

The final mesh-optimization objective is
\begin{equation}
\mathcal{L}_{\mathrm{mesh}}
=
\lambda_{\mathrm{N}}\mathcal{L}_{\mathrm{normal}}
+
\lambda_{\mathrm{DNC}}\mathcal{L}_{\mathrm{DNC}},
\label{eq:combined_normal_dnc_objective}
\end{equation}
where $\lambda_{\mathrm{N}}$ and $\lambda_{\mathrm{DNC}}$ control the global
strengths of normal supervision and DNC, respectively.

\subsection{Hybrid Three-Stage Optimization for Mesh Refinement}

City-Mesh3R~\cite{paul2026citymesh3r} adapts continuous remeshing~\cite{continuousremeshing} by combining Isotropic Adam with curvature-aware remeshing. Effective mesh refinement requires both accurate geometric optimization of vertex positions and appropriate topological refinement through adaptive allocation of mesh degrees-of-freedom (DOFs). While gradient-based optimization provides computationally efficient and scalable updates that naturally accommodate topology changes, it does not explicitly account for the  curvature of the optimization landscape, which can lead to suboptimal geometric configurations, particularly under the highly non-convex and anisotropic optimization landscape mentioned in Eq.~\eqref{eq:combined_normal_dnc_objective}. In contrast, loss-curvature-based optimization exploits local curvature for accurate geometric updates; however, dynamic remeshing changes the mesh degrees-of-freedom (DOFs), and parameter-space dimensionality, making the pre-remeshing curvature information inconsistent with the post-remeshing optimization landscape.

We therefore formulate mesh refinement as a \textbf{hybrid three-stage optimization framework} shown in Fig~\ref{fig:arch} :

\noindent
\textbf{\textit{Stage I: Pre-Refinement Geometry Optimization.}}
We first optimize the initial mesh $M_0$ using L-BFGS~\cite{moritz2016linearlyconvergentstochasticlbfgsalgorithm,liu1989lbfgs}:

For vertex coordinates $V$, L-BFGS approximates the inverse Hessian using recent curvature pairs
\begin{equation}
s_k=V_{k+1}-V_k,\qquad
y_k=\nabla\mathcal{L}(V_{k+1})-\nabla\mathcal{L}(V_k),
\end{equation}
without explicitly constructing the dense Hessian. This provides curvature-aware search directions while maintaining $\mathcal{O}(mn)$ memory for $m\ll 3N_v$. More importantly, Stage I produces a geometrically stabilized mesh $M_A$ before topology adaptation, reducing the risk that geometric artifacts drive incorrect remeshing decisions.

\noindent
\textbf{\textit{Stage II: Adaptive Geometry--Topology Refinement.}}
Starting from $M_A$, we jointly perform Isotropic Adam optimization and curvature-aware continuous remeshing.
The spatially varying reference edge-length field $L_{\mathrm{ref}}$, estimated from multi-view geometric cues and surface normal variations, controls edge splitting, collapse, and flipping. This stage therefore reallocates geometric DOFs toward high-curvature and structurally complex regions while reducing redundant DOFs in smooth regions. This stage produces fine-grained mesh $M_B$ from $M_A$.

\noindent
\textbf{\textit{Stage III: Post-Refinement Geometry Optimization.}}
The topology changes introduced in Stage II create new DOFs whose positions have not yet been fully optimized. We therefore perform a second L-BFGS optimization to get final geometry accurate mesh $M^\star$.
This final stage exploits loss-curvature information to accurately optimize both the original and newly introduced vertices.
Thus, the three stages serve complementary purposes:
\begin{equation}
\boxed{
M_0
\xrightarrow{\mathrm{Stage\ I}}
M_A
\xrightarrow{\mathrm{Stage\ II}}
M_B
\xrightarrow{\mathrm{Stage\ III}}
M^\star
}
\end{equation}
The ordering is essential: Stage I establishes a reliable geometric configuration for topology decisions, Stage II redistributes the finite geometric budget according to surface complexity, and Stage III accurately optimizes the newly adapted representation. Hence, the contribution is not the use of gradient-based or loss-curvature-based optimization or continuous remeshing individually, but their \textbf{deliberate three-stage integration} to jointly address geometric accuracy and adaptive representation in large-scale mesh reconstruction.

\subsection{Partition Boundary Stabilization}

City-Mesh3R~\cite{paul2026citymesh3r} reconstructs city-scale scenes by
partitioning the global sparse SfM model into overlapping spatial regions and
optimizing each partition independently. Each partition is initialized by
Poisson reconstruction of the dense point cloud from its selected views.
During refinement, however, City-Mesh3R retains the entire initialized mesh,
including geometry outside the partition, to provide support for differentiable
rendering and mesh optimization. This redundant geometry increases the number
of active vertices and faces and, consequently, the refinement runtime.

\medskip
\noindent
\begin{minipage}[t]{0.57\columnwidth}
Cropping the mesh before refinement removes this redundancy but creates an
\emph{open-boundary mesh}, whose boundary is induced by spatial partitioning
rather than a true scene discontinuity. Under continuous remeshing, repeated
edge collapses near these unsupported boundaries progressively erode the mesh,
causing the boundary to shrink inward and eventually collapse. Once this
support is lost, normal-based rendering supervision cannot reliably recover
the missing geometry, resulting in unstable optimization.
\end{minipage}
\hfill
\begin{minipage}[t]{0.40\columnwidth}
\vspace{0pt}
\centering
\captionsetup{
    font=scriptsize,
    skip=5pt
}
\includegraphics[width=\linewidth]
{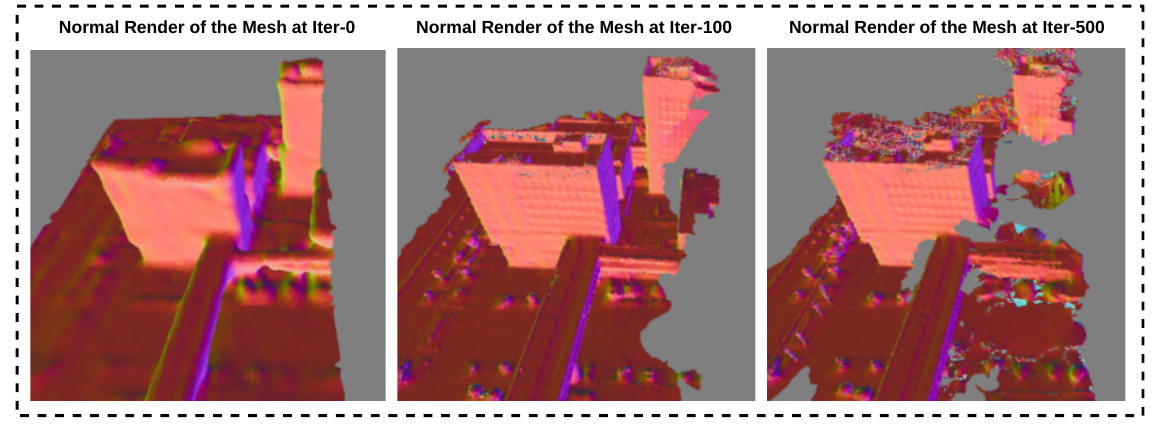}
\captionof{figure}{ Visualization of open-boundary mesh crumbling when cropped
using the partition OBB without a frozen boundary band or silhouette
regularization.}
\label{fig:without-obf_opt_failure_figure}
\end{minipage}
Let $\mathcal{B}_p$ denote the OBB of partition $p$, and
$\mathcal{M}_0^p=(\mathcal{V}_0^p,\mathcal{F}_0^p)$ its initial mesh.
Cropping yields $\mathcal{M}_0^p|_{\mathcal{B}_p}$, whose artificial boundary
$\partial\mathcal{M}_0^p$ is prone to this failure. Silhouette regularization
offers a straightforward alternative, but a weak silhouette term does not
prevent collapse, while a strong one over-constrains the mesh to preserve the
artificial crop boundary rather than follow the image observations.
We therefore introduce a \emph{frozen boundary support band}. Instead of
cropping exactly at $\mathcal{B}_p$, we retain a small margin
$\mathcal{B}_p^{+}$ and divide the mesh into an active optimization region and
a frozen support region. Both are used for rendering, but gradients are
suppressed for support-band vertices:
\begin{equation}
\mathcal{V}_{\rm act}=\{v:x_v\in\mathcal{B}_p\},\quad
\mathcal{V}_{\rm band}=\{v:x_v\in\mathcal{B}_p^{+}\!\setminus\!\mathcal{B}_p\},\quad
\frac{\partial\mathcal{L}}{\partial x_v}=0,\quad
v\in\mathcal{V}_{\rm band}.
\end{equation}
Edge split, collapse, and flip operations are likewise disabled whenever they
involve $\mathcal{V}_{\rm band}$. The frozen band thus acts as a fixed
geometric scaffold that prevents remeshing-induced boundary collapse while
leaving the partition interior unrestricted. This preserves normal-driven
refinement while reducing the number of optimized vertices, improving
stability and substantially lowering mesh-refinement runtime relative to
City-Mesh3R~\cite{paul2026citymesh3r}.

\vspace{-1em}
\section{Experiments and Results}
\label{sec:Experiments}
\subsection{Datasets and Implementation Details}

Our experiments cover five representative scenes drawn from two datasets: CUHK-LOWER, CUHK-UPPER, LFLS, and SZIIT from GauU-Scene \cite{xiong2024gauuscenescenereconstructionbenchmark}, and Residence from UrbanScene3D \cite{lin2022capturingreconstructingsimulatingurbanscene3d}. All methods are evaluated on the same hardware setup (2 $\times$ 48 GB NVIDIA A6000 Ada GPUs). For a fair comparison across methods, the runtime reported in the main quantitative table corresponds to the end-to-end pipeline runtime, starting from the sparse SfM input and ending with the final reconstructed mesh. In contrast, the runtime reported in the open-boundary-handling ablation refers only to the mesh-refinement stage and is summed across all scene partitions. All other details are mentioned in Sec.\ref{sup:implementation_details} of the supplementary material.

\begin{figure*}[!t]
\centering

\captionsetup{
    font=scriptsize,
    skip=5pt
}

\begin{minipage}[t]{0.52\textwidth}
\vspace{0pt}
\centering

\scriptsize
\setlength{\tabcolsep}{4pt}

\resizebox{\linewidth}{!}{%
\begin{tabular}{llcccc}
\toprule
\textbf{Scene} & \textbf{Method} &
\textbf{Precision $\uparrow$} &
\textbf{Recall $\uparrow$} &
\textbf{F1 $\uparrow$} &
\shortstack{\textbf{Time (min) $\downarrow$}} \\
\midrule

\multirow{4}{*}{LFLS}
& CityGS-v2
& 0.11313
& 0.11179
& 0.11245
& 296 \\

& CityGS-X
& \textcolor{blue}{0.15561}
& 0.14806
& 0.15174
& 87 \\

& City-Mesh3R
& 0.15418
& \textcolor{blue}{0.16549}
& \textcolor{blue}{0.15964}
& \textcolor{blue}{83} \\

& Ours
& \textcolor{ForestGreen}{\textbf{0.16483}}
& \textcolor{ForestGreen}{\textbf{0.17619}}
& \textcolor{ForestGreen}{\textbf{0.17032}}
& \textcolor{ForestGreen}{\textbf{64}} \\

\midrule

\multirow{4}{*}{SZIIT}
& CityGS-v2
& 0.09838
& 0.10253
& 0.10041
& 299 \\

& CityGS-X
& 0.10015
& 0.10324
& 0.10167
& 94 \\

& City-Mesh3R
& \textcolor{blue}{0.10435}
& \textcolor{blue}{0.11586}
& \textcolor{blue}{0.10980}
& \textcolor{blue}{92} \\

& Ours
& \textcolor{ForestGreen}{\textbf{0.11321}}
& \textcolor{ForestGreen}{\textbf{0.12559}}
& \textcolor{ForestGreen}{\textbf{0.11908}}
& \textcolor{ForestGreen}{\textbf{73}} \\

\midrule

\multirow{4}{*}{LOWER}
& CityGS-v2
& 0.17714
& 0.16724
& 0.17205
& 340 \\

& CityGS-X
& \textcolor{blue}{0.18570}
& 0.17157
& \textcolor{blue}{0.17836}
& \textcolor{ForestGreen}{\textbf{75}} \\

& City-Mesh3R
& 0.17487
& \textcolor{blue}{0.18174}
& 0.17824
& 95 \\

& Ours
& \textcolor{ForestGreen}{\textbf{0.18572}}
& \textcolor{ForestGreen}{\textbf{0.19035}}
& \textcolor{ForestGreen}{\textbf{0.18801}}
& \textcolor{ForestGreen}{\textbf{75}} \\

\midrule

\multirow{4}{*}{UPPER}

& CityGS-v2
& \textcolor{ForestGreen}{\textbf{0.25090}}
& \textcolor{blue}{0.20249}
& \textcolor{ForestGreen}{\textbf{0.22411}}
& 371 \\

& CityGS-X
& 0.23558
& 0.19294
& 0.21214
& \textcolor{ForestGreen}{\textbf{74}} \\

& City-Mesh3R
& 0.23659
& 0.19920
& 0.21629
& 113 \\

& Ours
& \textcolor{blue}{0.24360}
& \textcolor{ForestGreen}{\textbf{0.20404}}
& \textcolor{blue}{0.22207}
& \textcolor{blue}{86} \\

\bottomrule
\end{tabular}%
}

\vspace{0.55em}

\captionof{table}{
Quantitative comparison of whole-scene surface reconstruction
performance and end-to-end runtime on the GauU-Scene dataset against
recent city-scale methods~\cite{gao2025citygs,liu2024citygaussianv2,paul2026citymesh3r}.
Runtime denotes the complete evaluated pipeline starting from the sparse
SfM input and ending with the final reconstructed mesh. Best results are
highlighted in \textcolor{ForestGreen}{\textbf{green bold}}, second-best
in \textcolor{blue}{blue}.
}
\label{tab:sota_comparison_table}

\vspace{1.2em}

\scriptsize
\setlength{\tabcolsep}{3pt}

\resizebox{0.82\linewidth}{!}{%
\begin{tabular}{lccc}
\toprule
\textbf{Ablation}
& \textbf{P$\uparrow$}
& \textbf{R$\uparrow$}
& \textbf{F1$\uparrow$} \\
\midrule

Stage-1 $\rightarrow$ Stage-2
& 0.17633
& 0.17679
& 0.17656 \\

Stage-2 $\rightarrow$ Stage-3
& 0.17833
& 0.17976
& 0.17904 \\

Stage-1 $\rightarrow$ Stage-2 $\rightarrow$ Stage-3
& \textcolor{ForestGreen}{\textbf{0.18509}}
& \textcolor{ForestGreen}{\textbf{0.18799}}
& \textcolor{ForestGreen}{\textbf{0.18653}} \\

\bottomrule
\end{tabular}%
}

\vspace{0.55em}

\captionof{table}{
Ablation study of three-stage hybrid mesh optimization and
refinement on the CUHK-LOWER scene of the GauU-Scene dataset.
}
\label{tab:hybrid_opt_ablation_table}

\end{minipage}%
\hfill%
\begin{minipage}[t]{0.46\textwidth}
\vspace{0pt}
\centering

\scriptsize
\setlength{\tabcolsep}{3pt}

\resizebox{\linewidth}{!}{%
\begin{tabular}{llcccc}
\toprule
\textbf{Scene-Name} &
\textbf{Method Ablation} &
\textbf{P$\uparrow$} &
\textbf{R$\uparrow$} &
\textbf{F1$\uparrow$} &
\textbf{SI$\downarrow$} \\
\midrule

\multirow{5}{*}{LOWER}
& Original-Opt: N
& 0.17797
& 0.18376
& 0.18082
& 0.07116 \\

& Original-Opt: N+NC
& 0.17574
& 0.17386
& 0.17480
& \textcolor{Blue}{\textbf{0.00925}} \\

& Hybrid-Opt: N
& 0.17977
& \textcolor{Blue}{\textbf{0.18935}}
& \textcolor{Blue}{\textbf{0.18444}}
& 0.08101 \\

& Hybrid-Opt: N+NC
& \textcolor{Blue}{\textbf{0.18102}}
& 0.17993
& 0.18047
& \textcolor{ForestGreen}{\textbf{0.00310}} \\

& Hybrid-Opt: N+DNC
& \textcolor{ForestGreen}{\textbf{0.18572}}
& \textcolor{ForestGreen}{\textbf{0.19035}}
& \textcolor{ForestGreen}{\textbf{0.18801}}
& 0.01481 \\

\midrule

\multirow{5}{*}{LFLS}
& Original-Opt: N
& 0.15011
& 0.16288
& 0.15624
& 0.12938 \\

& Original-Opt: N+NC
& \textcolor{Blue}{\textbf{0.15786}}
& 0.16432
& 0.16102
& \textcolor{Blue}{\textbf{0.01615}} \\

& Hybrid-Opt: N
& 0.15450
& \textcolor{Blue}{\textbf{0.17180}}
& \textcolor{Blue}{\textbf{0.16270}}
& 0.14729 \\

& Hybrid-Opt: N+NC
& 0.15777
& 0.16530
& 0.16145
& \textcolor{ForestGreen}{\textbf{0.00563}} \\

& Hybrid-Opt: N+DNC
& \textcolor{ForestGreen}{\textbf{0.16483}}
& \textcolor{ForestGreen}{\textbf{0.17619}}
& \textcolor{ForestGreen}{\textbf{0.17032}}
& 0.02692 \\

\bottomrule
\end{tabular}%
}

\vspace{0.55em}

\captionof{table}{
Ablation of normal-only (N), normal-consistency (N+NC),
and detail-aware normal-consistency (N+DNC) losses with the original
and three-stage hybrid optimization on different scenes of the
GauU-Scene dataset. SI denotes the self-intersection ratio defined
in City-Mesh3R~\cite{paul2026citymesh3r}; lower is better.
Best results are shown in green, and second-best results are shown in blue.
}
\label{tab:nc_ablation_table}

\vspace{6em}

\scriptsize
\setlength{\tabcolsep}{3pt}

\resizebox{\linewidth}{!}{%
\begin{tabular}{lcccc}
\toprule
\textbf{Ablation}
& \textbf{P$\uparrow$}
& \textbf{R$\uparrow$}
& \textbf{F1$\uparrow$}
& \shortstack{\textbf{Time (min)}$\downarrow$} \\
\midrule

No-Crop (City-Mesh3R)
& 0.17487
& 0.18174
& 0.17824
& 30.5 \\

Crop without Silhouette loss
& \multicolumn{4}{c}{
\textcolor{red!70!black}{\textbf{Mesh Refinement Failure}}
} \\

Crop with Silhouette loss
& \textcolor{ForestGreen}{\textbf{0.17816}}
& 0.17685
& 0.17750
& 11 \\

Crop with BoundaryFreeze
& 0.17797
& \textcolor{ForestGreen}{\textbf{0.18376}}
& \textcolor{ForestGreen}{\textbf{0.18082}}
& \textcolor{ForestGreen}{\textbf{10}} \\

\bottomrule
\end{tabular}%
}

\vspace{0.55em}

\captionof{table}{
Ablation of partition-boundary handling on the CUHK-LOWER
scene of GauU-Scene. All configurations use the City-Mesh3R
mesh-refinement formulation; reported runtime is the total
mesh-refinement time summed across all scene partitions.
}
\label{tab:obf_ablation_table}

\end{minipage}
\par
\vspace{2.0em}

\includegraphics[
    width=1\textwidth
]{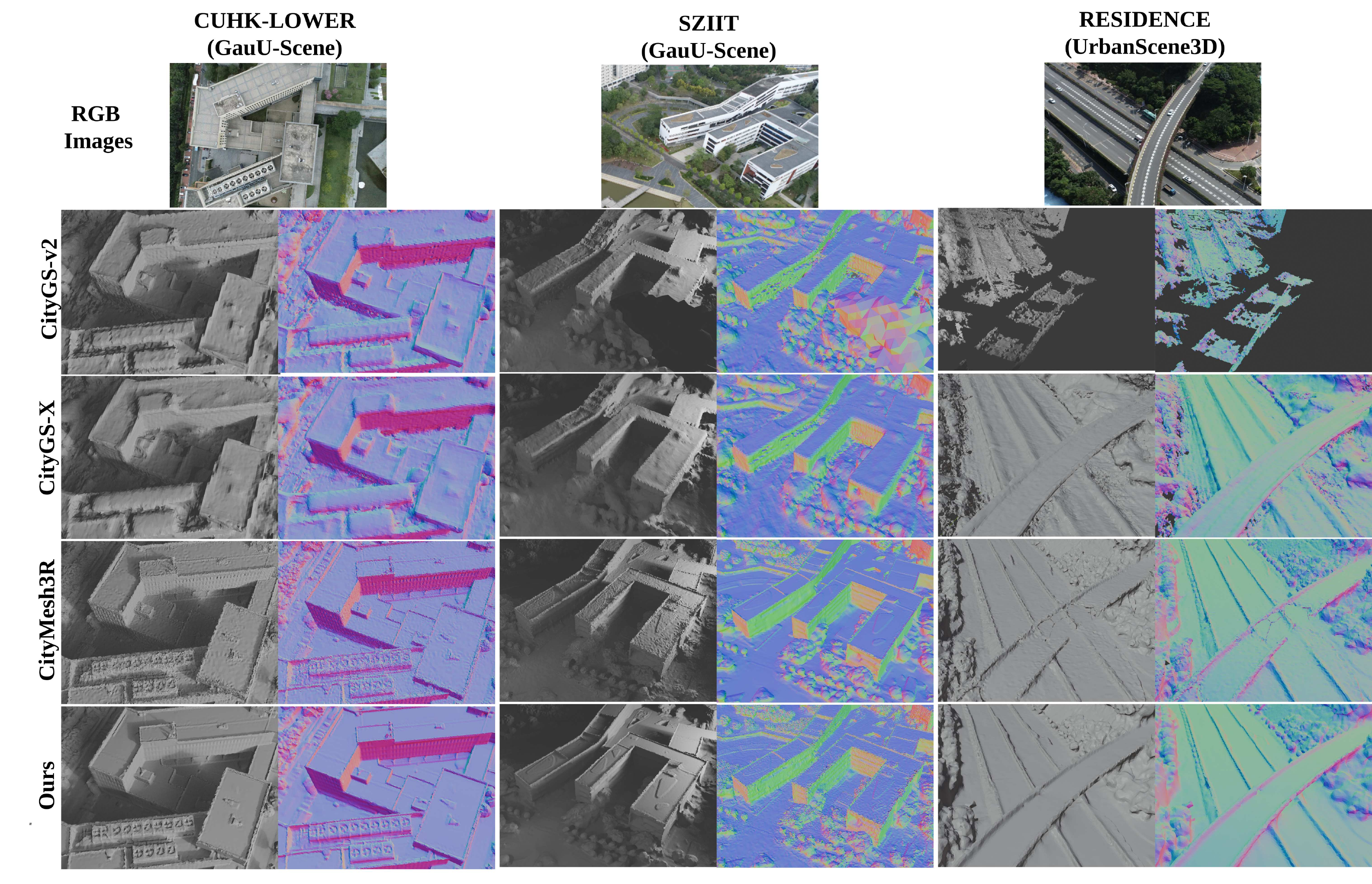}

\caption{
Qualitative comparison with recent city-scale surface reconstruction
methods: CityGS-v2~\cite{liu2024citygaussianv2},
CityGS-X~\cite{gao2025citygs}, and
City-Mesh3R~\cite{paul2026citymesh3r} on the
GauU-Scene~\cite{xiong2024gauu} (CUHK-LOWER and SZIIT) and
UrbanScene3D~\cite{lin2022capturingreconstructingsimulatingurbanscene3d}
(Residence) datasets. The leftmost column shows an input RGB image in a
nearby viewpoint among the sparse input views. Output meshes and surface
normals are rendered from nearby novel viewpoints. Compared with prior
methods, our approach produces mesh geometry with lesser noise and
geometric artifacts, while preserving fine-grained geometric details.}
\label{fig:Qual_main}

\end{figure*}

\vspace{-0.5em}
\subsection{Evaluation Protocol}
\label{sec:evaluation_protocol}

We evaluate whole-scene reconstruction using point-sampled precision, recall, and F-score against the GT point cloud, with prediction and GT samples compared using nearest-neighbor distances under a fixed threshold. For mesh-based reconstructions, however, the resulting scores additionally depend on how the continuous predicted surface is sampled, cropped, aligned, and thresholded. In particular, the released CityGS-v2 evaluation implementation~\cite{liu2024citygaussianv2} uses a prediction sampling budget tied to the mesh discretization and performs surface sampling before the final evaluation crop, which can introduce representation-dependent effects when meshes with different tessellation densities or exterior geometry are compared.

We therefore use a controlled evaluation protocol (Algorithm~\ref{alg:eval_protocol}, detailed in Sec.~\ref{sup:eval_protocol_details} of the supplementary material) that keeps the standard precision, recall, and F-score definitions unchanged while controlling their evaluation support. Specifically, it uses tessellation-independent fixed sampling budgets, separates registration support from final scoring support, performs crop-conditioned sampling within the common evaluation region, derives the distance threshold from the cropped GT point cloud, and repeats alignment and scoring over fixed random seeds. The same protocol and evaluation settings are applied to all methods reported in our quantitative comparison. These choices reduce dependence on mesh discretization, exterior geometry, and stochastic sampling, enabling a more consistent comparison of reconstructed surface geometry.

\vspace{-0.5em}
\subsection{Quantitative Comparison}
\noindent
\begin{minipage}[t]{0.6\columnwidth}
Table~1 reports whole-scene reconstruction results under a controlled evaluation protocol using identical prediction and GT sampling budgets for all methods, reducing the influence of mesh tessellation density on P/R/F1. Our method achieves the best F1-score on three of four scenes and the highest recall on all scenes, demonstrating improved surface completeness with competitive precision. Compared with City-Mesh3R, it consistently improves F1 while reducing end-to-end runtime by 20.7--23.9\% (22.2\% on average). Across the four scenes, our method also attains the lowest 
\end{minipage}%
\hfill%
\begin{minipage}[t]{0.4\columnwidth}
\vspace{0pt}
\centering
\captionsetup{
    font=scriptsize,
    skip=5pt
}
\includegraphics[width=\linewidth]
{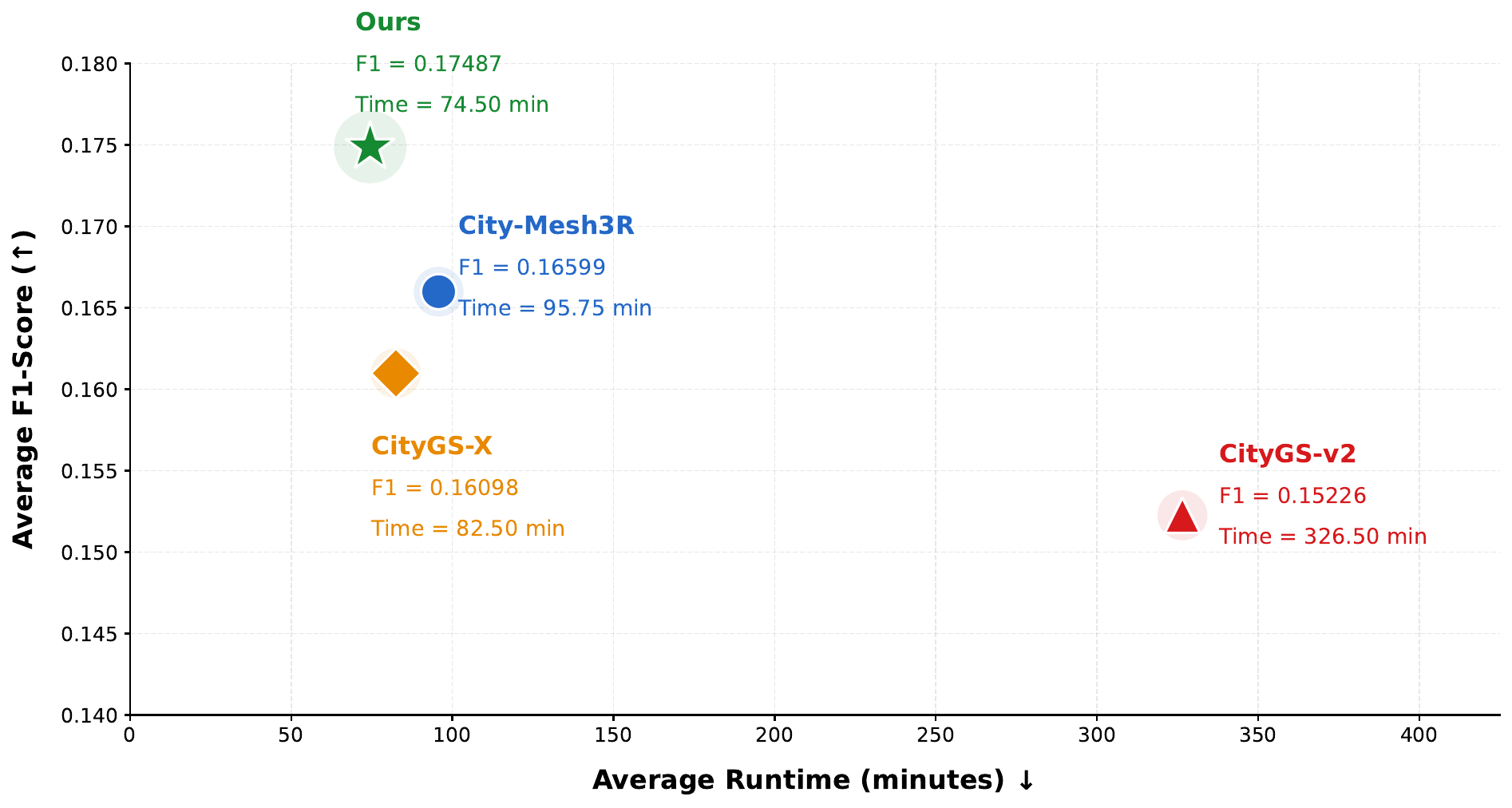}
\captionof{figure}{Average F1 Vs average Runtime plot for all methods.}
\label{fig:f1_vs_time_plot}
\end{minipage}
average runtime of 74.5 min, compared with 82.5, 95.75, and 326.5 min for CityGS-X, City-Mesh3R, and CityGS-v2, respectively, corresponding to reductions of 9.7\%, 22.2\%, and 77.2\%. Overall, these results demonstrate a favorable trade-off between surface fidelity and computational efficiency.

\vspace{-0.5em}
\raggedbottom
\subsection{Qualitative Comparison}
Figure~\ref{fig:Qual_main} compares reconstructed meshes and rendered normals on representative GauU-Scene and UrbanScene3D scenes. Gaussian-based baselines capture the overall layout but show noisy or incomplete surfaces, irregular normals, and artifacts near facades, roofs, roads, and thin structures. City-Mesh3R produces watertight meshes but still exhibits local waviness and distorted planar regions. In contrast, our method yields cleaner, more coherent geometry with smoother normals on roads and walls, while preserving sharp structural boundaries and fine urban details. These visual results support the quantitative trends, showing improved geometric fidelity and mesh regularity without excessive smoothing.

\subsection{Ablation Study}
\label{sec:surf_ablation_study}

\noindent\textbf{Open-Boundary Handling: }

Table~\ref{tab:obf_ablation_table} isolates boundary handling on the CUHK-LOWER scene. All configurations use the City-Mesh3R refinement formulation and differ only in partition-boundary treatment. The No-Crop setting follows City-Mesh3R~\cite{paul2026citymesh3r}, retaining redundant exterior geometry for boundary support. Although stable, this substantially increases refinement time. Cropping removes this overhead but exposes artificial open boundaries that collapse under continuous remeshing without stabilization.

Silhouette loss partially stabilizes the cropped mesh but trades off artificial-boundary preservation against normal-driven geometry, reducing recall and F-score. In contrast, our frozen boundary support band prevents collapse without using the silhouette as an optimization target. It reduces total refinement time across all partitions from 30.5 min to 10 min, a $3\times$ speedup, while achieving the highest recall and F1-score among all boundary-handling variants.

\noindent\textbf{Normal Consistency: }
Table~\ref{tab:nc_ablation_table} compares normal supervision (N), uniform
normal consistency (NC), and our detail-aware normal consistency (DNC) under
both the original City-Mesh3R and hybrid optimizers. Since the hybrid optimizer
converges consistently better, we focus on this setting. Normal-only refinement
preserves fine detail but introduces surface noise, waviness, and
self-intersections.
\noindent
\begin{minipage}[t]{0.56\columnwidth}
\vspace{0pt}
Uniform NC improves regularity by smoothing adjacent face normals, but
over-smooths sharp structures and reduces recall. DNC instead adapts
regularization to reference-normal detail, applying stronger smoothing in
planar regions and weaker smoothing at high-frequency structures. As shown in
Figure~\ref{fig:nc_ablation_figure}, this better preserves detail while
maintaining smooth surfaces.
\end{minipage}%
\hfill%
\begin{minipage}[t]{0.41\columnwidth}
\vspace{0pt}
\centering
\captionsetup{
    font=scriptsize,
    skip=5pt
}
\vspace{0.1em}
\includegraphics[width=\linewidth]
{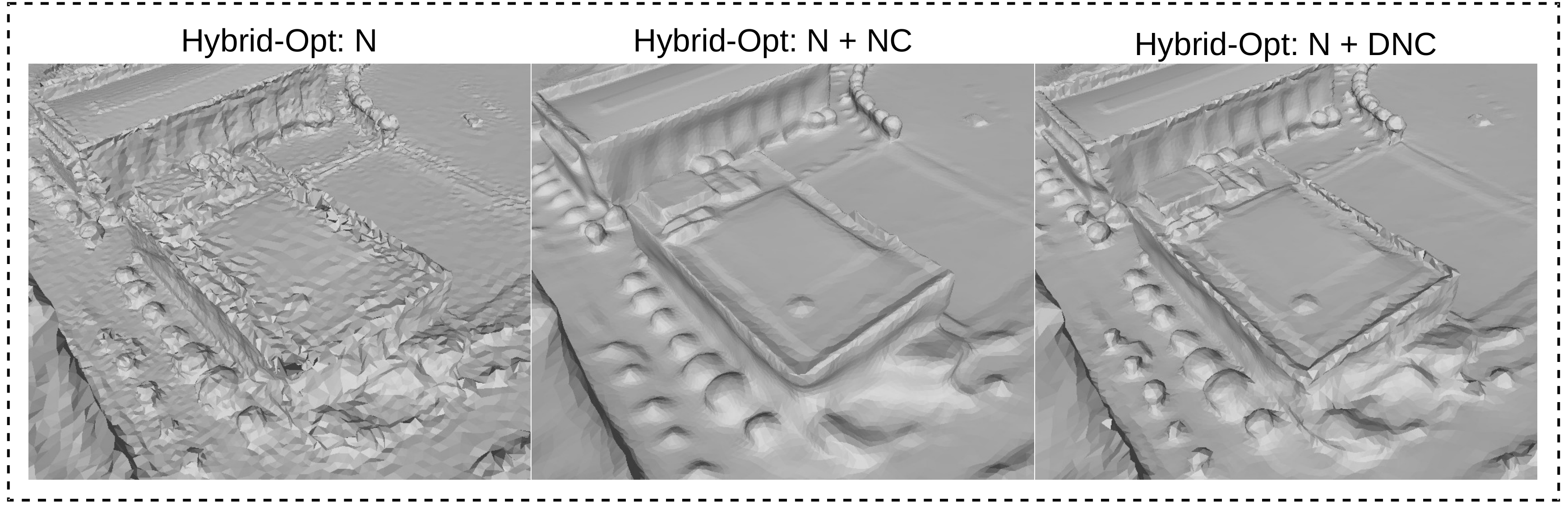}
\captionof{figure}{Qualitative comparison of normal consistency
regularization.}
\label{fig:nc_ablation_figure}
\end{minipage}\par
\medskip
\noindent Hybrid-Opt: N+DNC consequently achieves the best overall geometric accuracy,
outperforming both normal-only and uniform NC. Although it yields slightly more
self-intersections than uniform NC, DNC improves surface accuracy and mesh
quality over the original City-Mesh3R refinement, providing the best overall
trade-off between detail preservation and smoothness.

\noindent\textbf{Hybrid Optimization: }
Table~\ref{tab:hybrid_opt_ablation_table} validates the proposed three-stage hybrid refinement framework. Stage I followed by Stage II produces an accurate coarse geometry and adaptively enriches the mesh topology, but the newly introduced vertices are optimized only with a first-order optimizer. Conversely, Stage II followed by Stage III accurately optimizes the refined mesh but starts from a less accurate initial geometry, limiting topology adaptation.

The complete three-stage pipeline consistently achieves the best performance. Stage I provides an accurate global geometry for reliable remeshing, Stage II adaptively allocates geometric degrees of freedom, and Stage III refines the enriched mesh using second-order optimization. These results demonstrate that the sequential combination of second-order optimization and curvature-aware continuous remeshing is essential for accurate, geometrically consistent, and high-fidelity city-scale mesh reconstruction.

\section{Conclusion}
\label{sec:Conclusion}

We presented City-Mesh3R-v2, an improved mesh-refinement framework for scalable city-scale image-to-mesh reconstruction. Building upon City-Mesh3R, our method combines frozen-boundary stabilization, detail-aware normal consistency regularization, and a three-stage hybrid optimization strategy using L-BFGS and curvature-aware continuous remeshing. Across the evaluated GauU-Scene scenes, City-Mesh3R-v2 achieves the lowest average end-to-end runtime (sparse SFM to mesh surface) among the compared methods, with a 22.2\% reduction over City-Mesh3R, while boundary-supported cropping provides a 3$\times$ mesh refinement stage speedup. Overall, the proposed framework improves geometric fidelity, mesh quality, and computational efficiency for scalable, simulation-ready city-scale 3D reconstruction.

\bibliographystyle{plainnat}
\bibliography{main}

@String(CVPR= {IEEE Conf. Comput. Vis. Pattern Recog.})

@String(TOG= {ACM Trans. Graph.})

@String(AAAI = {AAAI})

@String(CVPR  = {CVPR})

@String(TOG   = {ACM TOG})

@misc{moritz2016linearlyconvergentstochasticlbfgsalgorithm,
      title={A Linearly-Convergent Stochastic L-BFGS Algorithm}, 
      author={Philipp Moritz and Robert Nishihara and Michael I. Jordan},
      year={2016},
      eprint={1508.02087},
      archivePrefix={arXiv},
      primaryClass={math.OC},
      url={https://arxiv.org/abs/1508.02087}, 
}

@misc{lin2022capturingreconstructingsimulatingurbanscene3d,
      title={Capturing, Reconstructing, and Simulating: the UrbanScene3D Dataset}, 
      author={Liqiang Lin and Yilin Liu and Yue Hu and Xingguang Yan and Ke Xie and Hui Huang},
      year={2022},
      eprint={2107.04286},
      archivePrefix={arXiv},
      primaryClass={cs.CV},
      url={https://arxiv.org/abs/2107.04286}, 
}

@misc{xiong2024gauuscenescenereconstructionbenchmark,
      title={GauU-Scene: A Scene Reconstruction Benchmark on Large Scale 3D Reconstruction Dataset Using Gaussian Splatting}, 
      author={Butian Xiong and Zhuo Li and Zhen Li},
      year={2024},
      eprint={2401.14032},
      archivePrefix={arXiv},
      primaryClass={cs.CV},
      url={https://arxiv.org/abs/2401.14032}, 
}

@article{liu2024citygaussianv2,
  title={Citygaussianv2: Efficient and geometrically accurate reconstruction for large-scale scenes},
  author={Liu, Yang and Luo, Chuanchen and Mao, Zhongkai and Peng, Junran and Zhang, Zhaoxiang},
  journal={arXiv preprint arXiv:2411.00771},
  year={2024}
}

@inproceedings{liu2024citygaussian,
  title={Citygaussian: Real-time high-quality large-scale scene rendering with gaussians},
  author={Liu, Yang and Luo, Chuanchen and Fan, Lue and Wang, Naiyan and Peng, Junran and Zhang, Zhaoxiang},
  booktitle={European Conference on Computer Vision},
  pages={265--282},
  year={2024},
  organization={Springer}
}

@inproceedings{turki2022mega,
  title={Mega-nerf: Scalable construction of large-scale nerfs for virtual fly-throughs},
  author={Turki, Haithem and Ramanan, Deva and Satyanarayanan, Mahadev},
  booktitle={Proceedings of the IEEE/CVF conference on computer vision and pattern recognition},
  pages={12922--12931},
  year={2022}
}

@article{zhang2024supernerf,
  title={SuperNeRF: High-precision 3D reconstruction for large-scale scenes},
  author={Zhang, Guangyun and Xue, Chaozhong and Zhang, Rongting},
  journal={IEEE Transactions on Geoscience and Remote Sensing},
  year={2024},
  publisher={IEEE}
}

@inproceedings{lin2024vastgaussian,
  title={Vastgaussian: Vast 3d gaussians for large scene reconstruction},
  author={Lin, Jiaqi and Li, Zhihao and Tang, Xiao and Liu, Jianzhuang and Liu, Shiyong and Liu, Jiayue and Lu, Yangdi and Wu, Xiaofei and Xu, Songcen and Yan, Youliang and others},
  booktitle={Proceedings of the IEEE/CVF Conference on Computer Vision and Pattern Recognition},
  pages={5166--5175},
  year={2024}
}

@inproceedings{chen2025gigags,
  title={GigaGS: 3D Gaussian Based Planar Representation for Large-Scene Surface Reconstruction},
  author={Chen, Junyi and Ye, Weicai and Wang, Yifan and Chen, Danpeng and Huang, Di and Ouyang, Wanli and Zhang, Guofeng and Qiao, Yu and He, Tong},
  booktitle={Proceedings of the AAAI Conference on Artificial Intelligence},
  volume={39},
  number={2},
  pages={2088--2096},
  year={2025}
}

@inproceedings{jiang2025horizon,
  title={Horizon-GS: Unified 3D Gaussian Splatting for Large-Scale Aerial-to-Ground Scenes},
  author={Jiang, Lihan and Ren, Kerui and Yu, Mulin and Xu, Linning and Dong, Junting and Lu, Tao and Zhao, Feng and Lin, Dahua and Dai, Bo},
  booktitle={Proceedings of the Computer Vision and Pattern Recognition Conference},
  pages={26789--26799},
  year={2025}
}

@article{li2024ulsr,
  title={ULSR-GS: ultra large-scale surface reconstruction Gaussian splatting with multi-view geometric consistency},
  author={Li, Zhuoxiao and Yao, Shanliang and Wu, Taoyu and Yue, Yong and Zhao, Wufan and Qin, Rongjun and Garcia-Fernandez, Angel F and Levers, Andrew and Zhu, Xiaohui},
  journal={arXiv preprint arXiv:2412.01402},
  year={2024}
}

@article{chen2024pgsr,
  title={Pgsr: Planar-based gaussian splatting for efficient and high-fidelity surface reconstruction},
  author={Chen, Danpeng and Li, Hai and Ye, Weicai and Wang, Yifan and Xie, Weijian and Zhai, Shangjin and Wang, Nan and Liu, Haomin and Bao, Hujun and Zhang, Guofeng},
  journal={IEEE Transactions on Visualization and Computer Graphics},
  year={2024},
  publisher={IEEE}
}

@article{xiong2024gauu,
  title={Gauu-scene: A scene reconstruction benchmark on large scale 3d reconstruction dataset using gaussian splatting},
  author={Xiong, Butian and Li, Zhuo and Li, Zhen},
  journal={arXiv preprint arXiv:2401.14032},
  year={2024}
}

@article{chen2024dogs,
  title={Dogs: Distributed-oriented gaussian splatting for large-scale 3d reconstruction via gaussian consensus},
  author={Chen, Yu and Lee, Gim Hee},
  journal={Advances in Neural Information Processing Systems},
  volume={37},
  pages={34487--34512},
  year={2024}
}

@article{gao2025citygs,
  title={Citygs-x: A scalable architecture for efficient and geometrically accurate large-scale scene reconstruction},
  author={Gao, Yuanyuan and Li, Hao and Chen, Jiaqi and Zou, Zhengyu and Zhong, Zhihang and Zhang, Dingwen and Sun, Xiao and Han, Junwei},
  journal={arXiv preprint arXiv:2503.23044},
  year={2025}
}

@inproceedings{tancik2022block,
  title={Block-nerf: Scalable large scene neural view synthesis},
  author={Tancik, Matthew and Casser, Vincent and Yan, Xinchen and Pradhan, Sabeek and Mildenhall, Ben and Srinivasan, Pratul P and Barron, Jonathan T and Kretzschmar, Henrik},
  booktitle={Proceedings of the IEEE/CVF conference on computer vision and pattern recognition},
  pages={8248--8258},
  year={2022}
}

@article{li2025geosvr,
  title={GeoSVR: Taming Sparse Voxels for Geometrically Accurate Surface Reconstruction},
  author={Li, Jiahe and Zhang, Jiawei and Zhang, Youmin and Bai, Xiao and Zheng, Jin and Yu, Xiaohan and Gu, Lin},
  journal={arXiv preprint arXiv:2509.18090},
  year={2025}
}

@inproceedings{guedon2024sugar,
  title={Sugar: Surface-aligned gaussian splatting for efficient 3d mesh reconstruction and high-quality mesh rendering},
  author={Gu{\'e}don, Antoine and Lepetit, Vincent},
  booktitle={Proceedings of the IEEE/CVF Conference on Computer Vision and Pattern Recognition},
  pages={5354--5363},
  year={2024}
}

@inproceedings{huang20242d,
  title={2d gaussian splatting for geometrically accurate radiance fields},
  author={Huang, Binbin and Yu, Zehao and Chen, Anpei and Geiger, Andreas and Gao, Shenghua},
  booktitle={ACM SIGGRAPH 2024 conference papers},
  pages={1--11},
  year={2024}
}

@article{yu2024gaussian,
  title={Gaussian opacity fields: Efficient adaptive surface reconstruction in unbounded scenes},
  author={Yu, Zehao and Sattler, Torsten and Geiger, Andreas},
  journal={ACM Transactions on Graphics (ToG)},
  volume={43},
  number={6},
  pages={1--13},
  year={2024},
  publisher={ACM New York, NY, USA}
}

@inproceedings{gao2025surfacesplat,
  title={SurfaceSplat: Connecting Surface Reconstruction and Gaussian Splatting},
  author={Gao, Zihui and Bian, Jia-Wang and Lin, Guosheng and Chen, Hao and Shen, Chunhua},
  booktitle={Proceedings of the IEEE/CVF International Conference on Computer Vision},
  pages={28525--28534},
  year={2025}
}

@article{lyu20243dgsr,
  title={3dgsr: Implicit surface reconstruction with 3d gaussian splatting},
  author={Lyu, Xiaoyang and Sun, Yang-Tian and Huang, Yi-Hua and Wu, Xiuzhe and Yang, Ziyi and Chen, Yilun and Pang, Jiangmiao and Qi, Xiaojuan},
  journal={ACM Transactions on Graphics (TOG)},
  volume={43},
  number={6},
  pages={1--12},
  year={2024},
  publisher={ACM New York, NY, USA}
}

@article{continuousremeshing,
author = {Palfinger, Werner},
title = {Continuous remeshing for inverse rendering},
journal = {Computer Animation and Virtual Worlds},
volume = {33},
number = {5},
pages = {e2101},
doi = {https://doi.org/10.1002/cav.2101},
url = {https://onlinelibrary.wiley.com/doi/abs/10.1002/cav.2101},
eprint = {https://onlinelibrary.wiley.com/doi/pdf/10.1002/cav.2101},
year = {2022}
}

@article{Held2025MeshSplatting,
  title = {MeshSplatting: Differentiable Rendering with Opaque Meshes},
  author = {Held, Jan and Son, Sanghyun and Vandeghen, Renaud and Rebain, Daniel and Gadelha, Matheus and Zhou, Yi and Cioppa, Anthony and Lin, Ming C. and Van Droogenbroeck, Marc and Tagliasacchi, Andrea},
  journal = {arXiv},
  year = {2025},
}

@misc{mai2025radiancemeshesvolumetricreconstruction,
      title={Radiance Meshes for Volumetric Reconstruction}, 
      author={Alexander Mai and Trevor Hedstrom and George Kopanas and Janne Kontkanen and Falko Kuester and Jonathan T. Barron},
      year={2025},
      eprint={2512.04076},
      archivePrefix={arXiv},
      primaryClass={cs.GR},
      url={https://arxiv.org/abs/2512.04076}, 
}

@article{guedon2025milo,
  title={Milo: Mesh-in-the-loop gaussian splatting for detailed and efficient surface reconstruction},
  author={Gu{\'e}don, Antoine and Gomez, Diego and Maruani, Nissim and Gong, Bingchen and Drettakis, George and Ovsjanikov, Maks},
  journal={ACM Transactions on Graphics (TOG)},
  volume={44},
  number={6},
  pages={1--15},
  year={2025},
  publisher={ACM New York, NY, USA}
}

@misc{wang2025mogeunlockingaccuratemonocular,
      title={MoGe: Unlocking Accurate Monocular Geometry Estimation for Open-Domain Images with Optimal Training Supervision}, 
      author={Ruicheng Wang and Sicheng Xu and Cassie Dai and Jianfeng Xiang and Yu Deng and Xin Tong and Jiaolong Yang},
      year={2025},
      eprint={2410.19115},
      archivePrefix={arXiv},
      primaryClass={cs.CV},
      url={https://arxiv.org/abs/2410.19115}, 
}

@InProceedings{paul2026citymesh3r,
    author    = {Paul, Sayan and Ghosh, Sourav and Katageri, Siddharth and Maity, Soumyadip and Sinha, Sanjana and Bhowmick, Brojeshwar},
    title     = {City-Mesh3R: Simulation-Ready City-Scale 3D Mesh Reconstruction from Multi-View Images},
    booktitle = {Proceedings of the IEEE/CVF Conference on Computer Vision and Pattern Recognition (CVPR) Workshops},
    month     = {June},
    year      = {2026},
    pages     = {49-58}
}

@InProceedings{Xiao_2026_CVPR,
    author    = {Xiao, Wenhui and Goan, Ethan and Cruz, Rodrigo Santa and Ahmedt-Aristizabal, David and Salvado, Olivier and Fookes, Clinton and Lebrat, Leo},
    title     = {In Depth We Trust: Reliable Monocular Depth Supervision for Gaussian Splatting},
    booktitle = {Proceedings of the IEEE/CVF Conference on Computer Vision and Pattern Recognition (CVPR) Workshops},
    month     = {June},
    year      = {2026},
    pages     = {360-369}
}

@INPROCEEDINGS{10655715,
  author={Chen, Ziyi and Wu, Xiaolong and Zhang, Yu},
  booktitle={2024 IEEE/CVF Conference on Computer Vision and Pattern Recognition (CVPR)}, 
  title={NC-SDF: Enhancing Indoor Scene Reconstruction Using Neural SDFs with View-Dependent Normal Compensation}, 
  year={2024},
  volume={},
  number={},
  pages={5155-5165},
  doi={10.1109/CVPR52733.2024.00493}
  }

@article{liu1989lbfgs,
  author    = {Dong C. Liu and Jorge Nocedal},
  title     = {On the Limited Memory BFGS Method for Large Scale Optimization},
  journal   = {Mathematical Programming},
  volume    = {45},
  number    = {1--3},
  pages     = {503--528},
  year      = {1989},
  doi       = {10.1007/BF01589116}
}

\clearpage
\maketitlesupplementary

\section{Evaluation Details}
\label{sup:eval_details}

\subsection{Our Evaluation Protocol Details}
\label{sup:eval_protocol_details}

We evaluate whole-scene reconstruction using point-sampled precision, recall, and F-score against the GT point cloud. The metric itself is standard: prediction and GT samples are compared using nearest-neighbor distances under a fixed distance threshold. However, for mesh-based reconstructions, an additional evaluation procedure is required to convert the continuous predicted surface into a finite point set. Consequently, the reported scores can depend not only on the reconstructed surface geometry, but also on how the predicted mesh is sampled, cropped, aligned, and thresholded.

Inspection of the released CityGS-v2 evaluation implementation~\cite{liu2024citygaussianv2}%
\footnote{\url{https://github.com/Linketic/CityGaussian/blob/main/tools/eval_tnt/run.py}}
shows that the prediction sampling budget is tied to the mesh discretization, and that surface sampling, spatial cropping, registration, and threshold estimation are coupled in ways that can introduce representation-dependent effects when meshes with substantially different tessellation densities or exterior geometry are compared.

We therefore use a controlled evaluation protocol (Algorithm~\ref{alg:eval_protocol}) that keeps the standard precision, recall, and F-score definitions unchanged while explicitly controlling the construction of their evaluation support.

All methods reported in our quantitative comparison are evaluated using the same protocol, sampling budgets, crop regions, registration procedure, threshold computation, and random seeds. Thus, we do not combine scores obtained using different evaluation implementations.

\paragraph{Tessellation-independent sampling.}
The released CityGS-v2 evaluation implementation~\cite{liu2024citygaussianv2} samples the predicted mesh using a budget tied to the mesh discretization, namely the sum of the numbers of vertices and faces. Consequently, two meshes representing similar underlying surfaces can contribute substantially different numbers of prediction samples solely because they use different tessellation densities. This is particularly relevant when comparing densely tessellated meshes with adaptive meshes, which intentionally allocate different numbers of geometric primitives across the surface.

To decouple metric sampling from mesh discretization, we use a fixed prediction and GT sampling budget for all methods, independent of the predicted mesh vertex or face count. This ensures that the number of surface samples used for metric computation is controlled consistently across reconstruction methods.

\paragraph{Decoupled registration and metric support.}
We use separate spatial and sampling supports for residual alignment and final metric computation. The evaluation crop used by CityGS-v2~\cite{liu2024citygaussianv2} and CityMesh3R~\cite{paul2026citymesh3r} is defined in the GT coordinate frame. Applying this crop tightly to a prediction before residual alignment can remove useful boundary geometry when small residual pose or scale errors remain, thereby making registration sensitive to the initial alignment.

We therefore use a slightly inflated crop and an independent sample set for registration. Residual alignment is estimated from this enlarged support, after which the complete prediction is transformed. Final precision, recall, and F-score are then computed using independently sampled points from the exact CityMesh3R evaluation crop. Thus, the samples used to estimate residual alignment do not determine the samples subsequently used for scoring.

\paragraph{Crop-conditioned metric support.}
For final scoring, we construct the metric support directly within the common evaluation domain. The GT point cloud is cropped before sampling, while mesh predictions are sampled by rejection conditioned on the CityMesh3R evaluation crop. This differs from a sample-then-crop procedure, where the effective number and spatial distribution of samples remaining inside the evaluation region can depend on the amount of exterior geometry and the global mesh tessellation.

Our crop-conditioned sampling ensures that every method contributes the same prescribed number of pre-voxelization samples from the same spatial evaluation region. The distance threshold is also computed from nearest-neighbor statistics of the cropped GT point cloud, rather than from geometry outside the scoring domain, so that the tolerance reflects the point density of the region actually being evaluated.

\paragraph{Seeded repeated evaluation.}
Mesh-surface sampling and the support selected for residual registration are stochastic. A single evaluation run can therefore depend on a particular random sample, especially for large scenes with spatially non-uniform geometry. We repeat the complete alignment and scoring procedure over a fixed set of random seeds and report aggregate precision, recall, and F-score statistics. The same seeds and evaluation settings are used for every reconstruction method, reducing sensitivity to stochastic sampling and improving reproducibility.

Overall, our protocol does not modify the definitions of point-based precision, recall, or F-score. Instead, it controls how their evaluation support is constructed so that reconstructed surfaces with different tessellation densities and exterior extents are compared under identical sampling and spatial conditions. This is particularly relevant for curvature-aware adaptive remeshing, where mesh density is intentionally non-uniform and should not itself affect the geometric evaluation score.


\begin{algorithm}[t]
\caption{Whole-scene evaluation protocol used in our experiments.}
\label{alg:eval_protocol}
\begin{algorithmic}[1]

\Require Predicted mesh $M_0$, GT point cloud $G_0$, input-to-evaluation transform $T_{E\leftarrow 0}$, CityMesh3R crop volume $\mathcal{C}$, metric sample count $N_m$, registration sample count $N_r$, seed set $\mathcal{S}$, threshold multiplier $\eta$, voxel factor $\rho$.

\Ensure Aggregate precision, recall, and F-score.

\Statex \hspace{-\algorithmicindent}\textbf{Notation:}
$\mathrm{SampleMeshCropCond}(M,\mathcal{V},N,s)$ denotes rejection sampling of $N$ mesh-surface points from mesh $M$ conditioned on crop volume $\mathcal{V}$.

\State Transform prediction and GT into the evaluation/crop frame:
\Statex \hspace{\algorithmicindent}
$M_E \gets T_{E\leftarrow 0}(M_0)$
\Statex \hspace{\algorithmicindent}
$G_E \gets T_{E\leftarrow 0}(G_0)$

\State Crop GT by the CityMesh3R evaluation crop:
\Statex \hspace{\algorithmicindent}
$G_{\mathcal{C}} \gets \mathrm{Crop}(G_E,\mathcal{C})$

\State Compute the distance threshold from cropped GT density:
\Statex \hspace{\algorithmicindent}
$\tau \gets \eta \cdot \mathrm{MeanNN}(G_{\mathcal{C}})$

\State Set voxel size:
\Statex \hspace{\algorithmicindent}
$v \gets \rho\tau$

\State Construct registration crop $\mathcal{C}_{\mathrm{reg}}$ by slightly inflating $\mathcal{C}$.

\For{each seed $s \in \mathcal{S}$}
    \Statex \textit{// Registration}
    \State Sample registration support:
    \Statex \hspace{\algorithmicindent}
    $G_r \gets \mathrm{Sample}(
        \mathrm{Crop}(G_E,\mathcal{C}_{\mathrm{reg}}),
        N_r,s)$
    \Statex \hspace{\algorithmicindent}
    
    $P_r \gets \mathrm{SampleMeshCropCond}(
    M_E,\mathcal{C}_{\mathrm{reg}},N_r,s)$

    \State Estimate residual pred-to-GT alignment $A_s$ with point-to-point Sim(3) ICP from $P_r$ to $G_r$.

    \State Align the full prediction mesh:
    \Statex \hspace{\algorithmicindent}
    $\hat{M}_E \gets A_s(M_E)$

    \Statex \textit{// Metric sampling}
    \State Sample metric support:
    \Statex \hspace{\algorithmicindent}
    $G_m \gets \mathrm{Sample}(G_{\mathcal{C}},N_m,s)$
    \Statex \hspace{\algorithmicindent}
    
    $P_m \gets \mathrm{SampleMeshCropCond}(
    \hat{M}_E,\mathcal{C},N_m,s)$

    \Statex \textit{// Metric computation}
    \State Voxel downsample:
    \Statex \hspace{\algorithmicindent}
    $G_v \gets \mathrm{VoxelDownsample}(G_m,v)$
    \Statex \hspace{\algorithmicindent}
    $P_v \gets \mathrm{VoxelDownsample}(P_m,v)$

    \State Compute nearest-neighbor distances:
    \Statex \hspace{\algorithmicindent}
    $d_{P\rightarrow G}$ from $P_v$ to $G_v$
    \Statex \hspace{\algorithmicindent}
    $d_{G\rightarrow P}$ from $G_v$ to $P_v$

    \State $\mathrm{Prec}_s \gets
    \frac{1}{|P_v|}
    \sum_{p\in P_v}
    \mathbf{1}[d_{P\rightarrow G}(p)<\tau]$

    \State $\mathrm{Rec}_s \gets
    \frac{1}{|G_v|}
    \sum_{g\in G_v}
    \mathbf{1}[d_{G\rightarrow P}(g)<\tau]$

    \State $\mathrm{F}_s \gets
    \frac{2\mathrm{Prec}_s\mathrm{Rec}_s}
    {\mathrm{Prec}_s+\mathrm{Rec}_s}$
\EndFor

\State Report aggregate statistics over
\Statex \hspace{\algorithmicindent}
$\{(\mathrm{Prec}_s,\mathrm{Rec}_s,\mathrm{F}_s):s\in\mathcal{S}\}$.
\end{algorithmic}
\end{algorithm}


\begin{figure*}[ht!]
    \centering
    \includegraphics[width=0.95\textwidth]{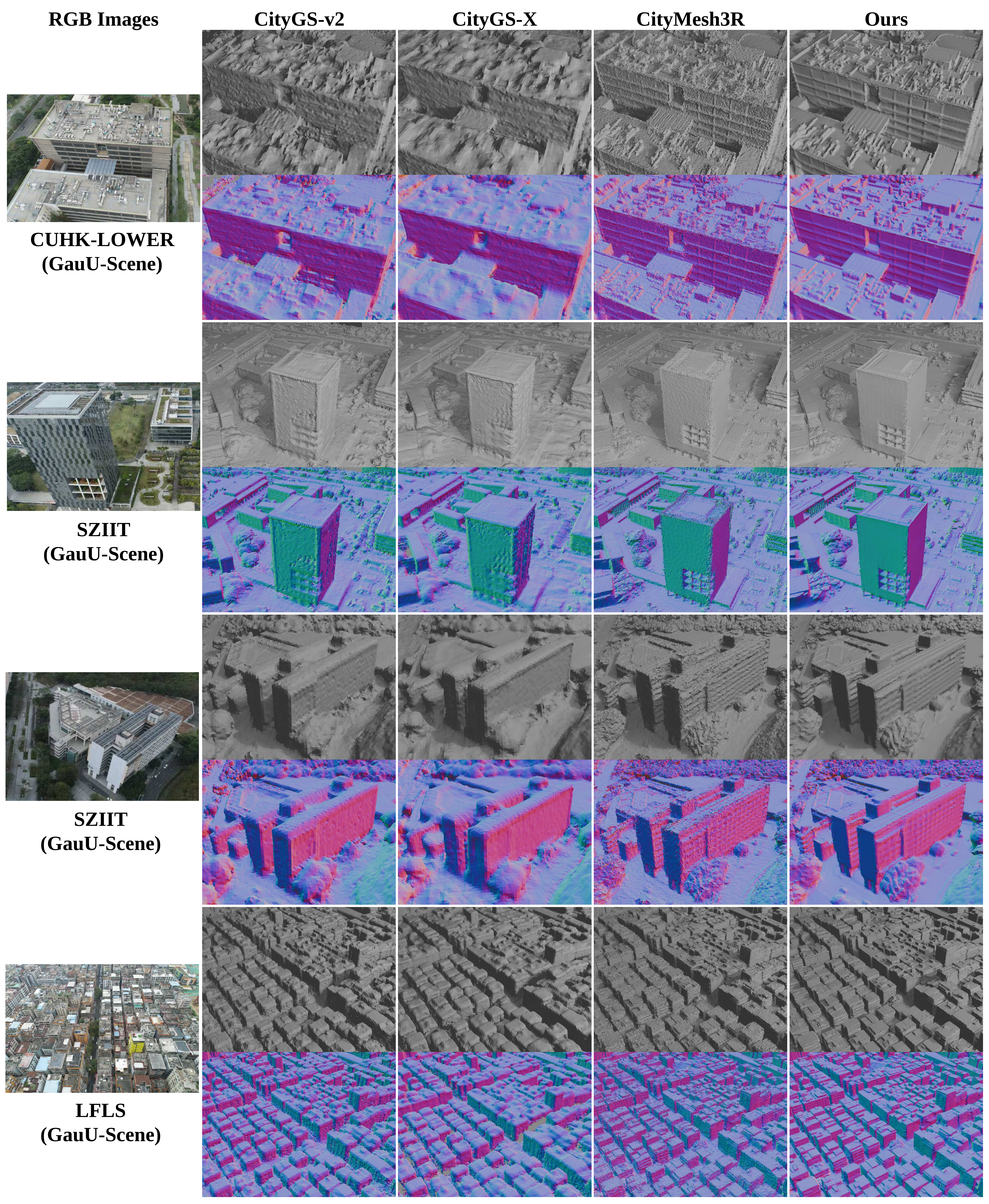}

    \caption{Additional Qualitative comparison with recent city-scale surface
    reconstruction methods: CityGS-v2~\cite{liu2024citygaussianv2},
    CityGS-X~\cite{gao2025citygs}, and City-Mesh3R~\cite{paul2026citymesh3r}
    on the GauU-Scene~\cite{xiong2024gauu} (CUHK-LOWER, SZIIT, LFLS) dataset.
    The leftmost column shows an input RGB image of a viewpoint among the sparse
    input views. Output meshes and surface normals are rendered from nearby novel
    viewpoints. Compared with prior methods, our approach produces mesh geometry
    with lesser noise and geometric artifacts, while preserving fine-grained
    geometric details.} 

    \label{fig:Qual_suppl_1}

    \vspace{2pt}

\end{figure*}

\begin{figure*}[ht!]
    \centering
    \includegraphics[width=\textwidth]{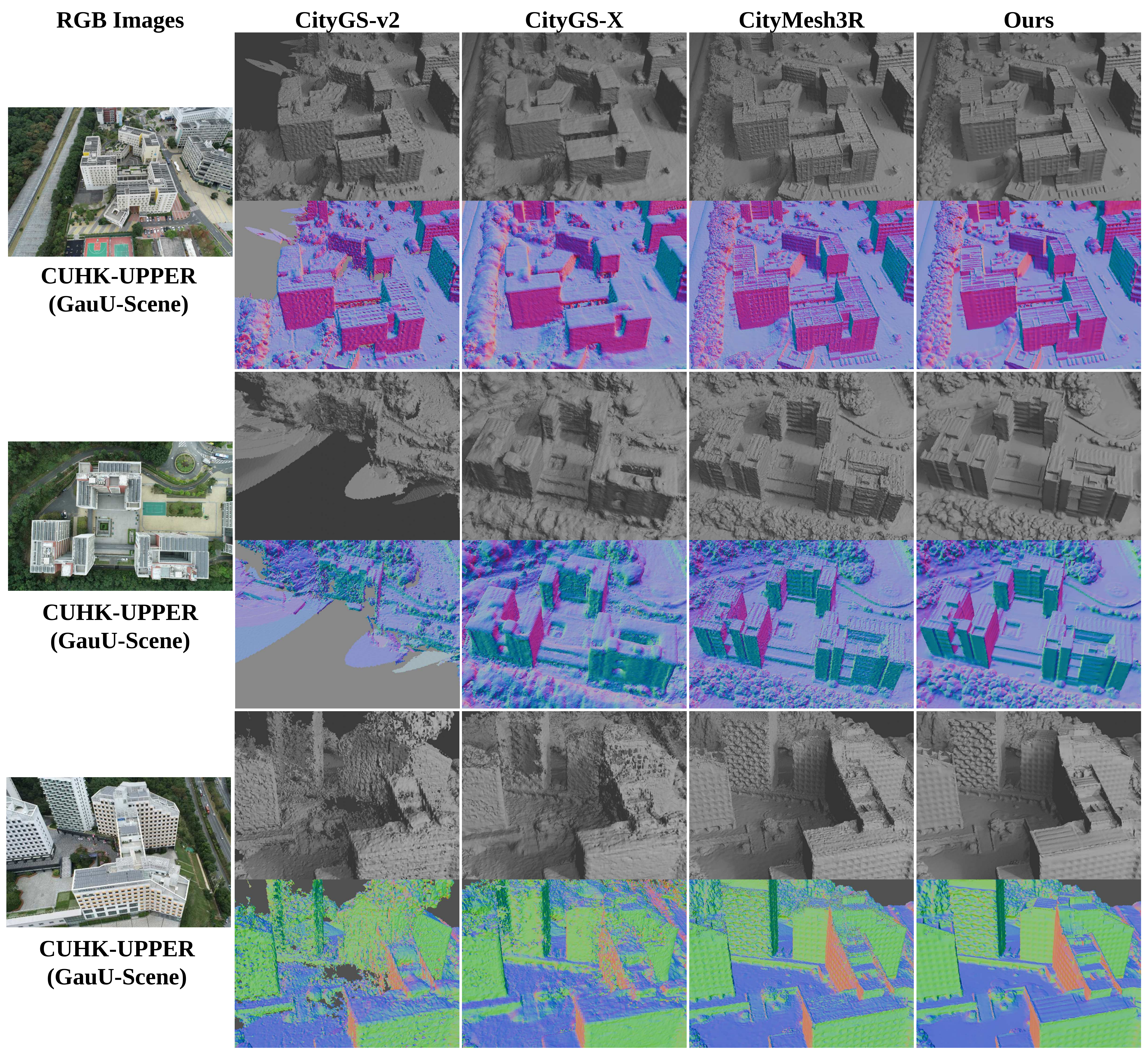}
    \caption{Additional Qualitative comparison with recent city-scale surface reconstruction methods: CityGS-v2~\cite{liu2024citygaussianv2}, CityGS-X~\cite{gao2025citygs}, and City-Mesh3R~\cite{paul2026citymesh3r} on the GauU-Scene~\cite{xiong2024gauu} (CUHK-UPPER) dataset. The leftmost column shows an input RGB image of a viewpoint among the sparse input views. Output meshes and surface normals are rendered from nearby novel viewpoints. Compared with prior methods, our approach produces mesh geometry with lesser noise and geometric artifacts, while preserving fine-grained geometric details. }
    \label{fig:Qual_suppl_2}
\end{figure*}


\section{Implementation Details}
\label{sup:implementation_details}

\subsection{Method implementation.}
Unless otherwise specified, the dense reconstruction, curvature-aware remeshing,
and mesh-stitching components unchanged from City-Mesh3R follow
\cite{paul2026citymesh3r}. All optimization and loss parameters used by the
proposed three-stage refinement are shared across scenes. For detail-aware normal
consistency, $\phi(\cdot)$ is implemented as global min--max normalization of
the reference-normal gradient magnitudes, where the minimum and maximum are
computed jointly over the normal-gradient values from all views associated with
the partition. The multi-view aggregation operator $\mathrm{agg}(\cdot)$ is
implemented using the 75th percentile (P75) over valid visible views. The
vertex- and edge-level detail confidences, $D_v$ and $D_e$, are recomputed after
each remeshing step; this update is lightweight and is therefore performed at
every remeshing iteration. Following City-Mesh3R, the Stage-II remeshing interval
is one optimization iteration. For partition-boundary stabilization, each
partition's oriented bounding box (OBB) is uniformly inflated by a fixed
percentage to retain a frozen support mesh for differentiable rendering. The
implementation parameters used throughout our experiments are summarized in
Table~\ref{tab:method_impl}.

\begin{table}[b]
\centering
\small
\begin{tabular}{lc}
\toprule
Parameter & Value \\
\midrule
$\lambda_N$ & 0.925 \\
$\lambda_{\mathrm{DNC}}$ & 0.075 \\
$\alpha_{\min}$ & 0.05 \\
\midrule
Stage-I/III L-BFGS outer iterations & 100 \\
Stage-I/III L-BFGS max inner iterations & 10 \\
Stage-I/III L-BFGS learning rate & 0.5 \\
Stage-I/III L-BFGS history size & 20 \\
\midrule
Stage-II Isotropic-Adam iterations & 100 \\
Stage-II learning rate & 0.3 \\
\midrule
Partition OBB inflation & 20\% \\
\bottomrule
\end{tabular}

\caption{Implementation parameters for the proposed mesh-refinement framework.
All parameters are shared across scenes. Stages I and III use identical L-BFGS
settings. For L-BFGS, outer iterations denote the number of optimizer steps,
while max inner iterations denote the maximum L-BFGS iterations performed
within each optimizer step.}
\label{tab:method_impl}
\end{table}

\subsection{Evaluation protocol implementation.}
All methods are evaluated using the same controlled protocol described in
Algorithm~\ref{alg:eval_protocol}. Within each scene, identical sampling budgets,
crop regions, registration settings, threshold computation, and random seeds are
used for every method. The metric and registration sample counts are chosen
scene-wise to account for differences in scene size and spatial scale, while the
remaining evaluation settings are shared globally across all scenes. Quantities
derived internally by the protocol, such as the distance threshold $\tau$ and
voxel size $v$, are not treated as independent hyperparameters. The complete
evaluation settings are summarized in Table~\ref{tab:eval_impl}.

\begin{table}[t]
\centering

\small
\begin{tabular}{lccccc}
\toprule
Parameter & Global & LOWER & UPPER & LFLS & SZIIT \\
\midrule
Metric sample count $N_m$ & -- & 5M & 10M & 8M & 15M \\
Registration sample count $N_r$ & -- & 0.5M & 1M & 0.8M & 1.5M \\
Random seed set $S$ & \{0,1,2,3,4\} & -- & -- & -- & -- \\
Threshold multiplier $\eta$ & 1.5 & -- & -- & -- & -- \\
Voxel factor $\rho$ & 0.5 & -- & -- & -- & -- \\
Registration-crop inflation & 10\% & -- & -- & -- & -- \\
\bottomrule
\end{tabular}

\caption{Implementation parameters for the controlled whole-scene evaluation
protocol. Scene-specific sampling budgets are shared by all methods evaluated
on the corresponding scene.}
\label{tab:eval_impl}
\end{table}

\end{document}